\documentclass[10pt,a4paper,twocolumn]{article}
\usepackage[utf8]{inputenc}
\usepackage[T1]{fontenc}
\usepackage{lmodern}
\usepackage[american]{babel}
\usepackage[top=18mm,bottom=20mm,left=17mm,right=17mm,footskip=10mm]{geometry}
\usepackage{microtype}
\usepackage{amsmath,amssymb}
\usepackage{graphicx,booktabs,tabularx}
\usepackage{algorithm,algpseudocode}
\usepackage[font=small,labelfont=bf,labelsep=period,skip=5pt]{caption}
\usepackage{enumitem}
\usepackage[numbers,sort&compress]{natbib}
\usepackage{titlesec}
\usepackage{xurl,flushend}
\usepackage[hidelinks,unicode]{hyperref}
\hypersetup{
  pdftitle={Self-Training with Confidence-Filtered Pseudo-Labels for Domain-Adapted Breast MRI Lesion Segmentation},
  pdfauthor={Neel Kanwal, Matthan Caan, Siri Helene Bertelsen Brandal, Oliver Marcel Geier},
  pdfkeywords={Breast MRI, Lesion segmentation, Motion correction, Self-training, Domain adaptation, Ensemble, Breast cancer}
}
\graphicspath{{figures/}}
\setlist[enumerate]{leftmargin=*,itemsep=3pt,topsep=4pt,parsep=0pt}
\newcommand{\etal}{\textit{et~al.}}

\algrenewcommand\algorithmicindent{1em}
\titleformat{\section}{\large\bfseries\raggedright}{\thesection}{.6em}{}
\titleformat{\subsection}{\normalsize\bfseries\raggedright}{\thesubsection}{.6em}{}
\titlespacing*{\section}{0pt}{11pt plus 2pt minus 2pt}{5pt}
\titlespacing*{\subsection}{0pt}{9pt plus 2pt minus 1pt}{4pt}
\begin{document}
\twocolumn[{%
\begin{minipage}{\textwidth}
\centering
{\LARGE\bfseries Self-Training with Confidence-Filtered Pseudo-Labels\\[2pt]for Domain-Adapted Breast MRI Lesion Segmentation\par}
\vspace{10pt}
{\large Neel Kanwal\textsuperscript{1,*}\qquad Matthan Caan\textsuperscript{2}\qquad Siri Helene Bertelsen Brandal\textsuperscript{3}\qquad Oliver Marcel Geier\textsuperscript{1}\par}
\vspace{6pt}
{\footnotesize
\textsuperscript{1}Department of Diagnostic Physics, Division of Radiology and Nuclear Medicine, Oslo University Hospital, Oslo, Norway\\[1pt]
\textsuperscript{2}Department of Biomedical Engineering and Physics, Amsterdam University Medical Center UMC, Amsterdam, The Netherlands\\[1pt]
\textsuperscript{3}Department of Breast Diagnostics, Division of Radiology and Nuclear Medicine, Oslo University Hospital, Oslo, Norway\\[3pt]
\textsuperscript{*}Corresponding author: \href{mailto:neekan@ous-hf.no}{neekan@ous-hf.no}\par}
\vspace{12pt}
{\large\bfseries Abstract\par}
\vspace{4pt}
\begin{minipage}{.98\textwidth}
\small
Deep learning (DL) models for breast lesion segmentation in breast dynamic contrast-enhanced magnetic resonance imaging (DCE-MRI) are typically developed on curated multicenter data and can lose accuracy when applied at hospitals whose scanners and protocols differ from those represented in the training data. Manual annotation of breast lesions for local retraining is time-consuming and can vary with the radiologist’s experience. Patient motion and differences in image quality further complicate model transfer. We therefore propose confidence-filtered self-training to adapt these models without requiring additional expert annotations. First, we customize a multi-step preprocessing pipeline to correct intensity inhomogeneity, co-register DCE-MRI volumes to compensate for nonrigid motion, standardize voxel spacing, and normalize image intensity. Next, we used nnU-Net trained on the public MAMA-MIA dataset for binary lesion segmentation. We apply it to unlabeled DCE-MRI examinations from two hospitals and threshold the predicted lesion probabilities to generate binary pseudo-labels. Finally, we use these confidence-filtered pseudo-labels to fine-tune three models, two trained separately on data from the respective hospitals, and a third trained on pooled data from both. We combine their predictions by mean-logit fusion. We retain the source architecture and normalization and evaluate segmentation against expert lesion masks. Preprocessing increased the mean Dice by 43\% in the 20 high-motion examinations selected from the MAMA-MIA test set. In the local test set, the self-trained ensemble achieved a mean Dice of 0.438 compared to 0.364 for the pretrained model and improved lesion overlap in 18 of 20 examinations. The proposed method enables local fine-tuning without new expert annotations.
\par\vspace{6pt}
\noindent\footnotesize\textbf{Keywords:} Breast MRI, Lesion segmentation, Motion correction, Self-training, Domain adaptation, ensemble, Breast Cancer
\end{minipage}
\end{minipage}
\vspace{12pt}
\begin{minipage}{\textwidth}

\centering
\includegraphics[width=0.94\linewidth]{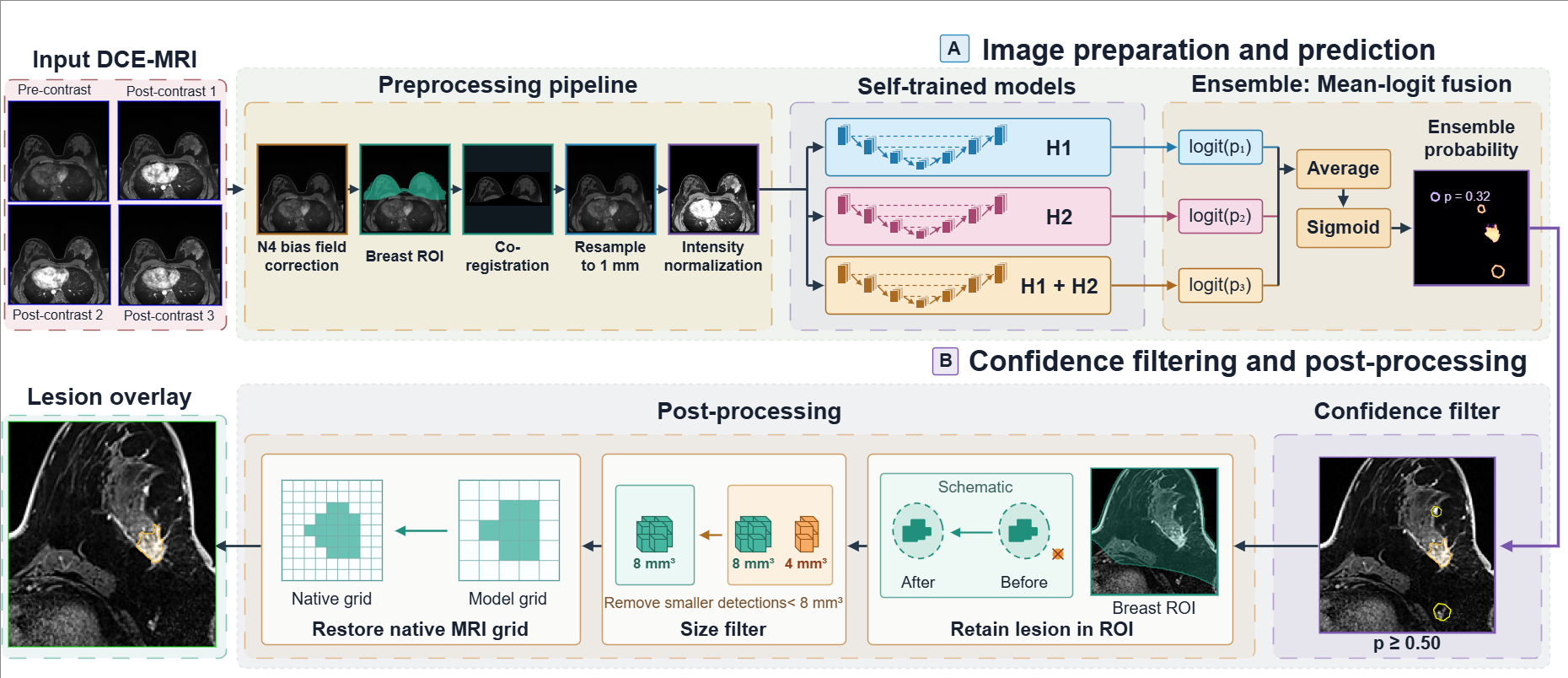}
\captionsetup{hypcap=false}\captionof{figure}{\textbf{Graphical overview of breast DCE-MRI lesion segmentation at inference.}
\textbf{(A) Image preparation and prediction:} Four DCE-MRI sequences undergo N4 bias field correction, co-registration, resampling to 1~mm isotropic spacing, and intensity normalization. Predictions from the three self-trained models are combined by mean-logit fusion.
\textbf{(B) Inference thresholding and post-processing:} The fused prediction is thresholded at $p\geq0.50$ to form the inference mask. Components with insufficient breast ROI overlap or a lesion volume below $8\,\mathrm{mm}^{3}$ are removed.
The final lesion mask is overlaid on the input MRI.}
\label{fig:1}
\end{minipage}
\vspace{5pt}
}]

\section{Introduction}
\label{sec:introduction}

The International Agency for Research on Cancer projected approximately 2.5 million new breast cancer cases and 711,000 deaths among women worldwide for 2025~\citep{iarcCancerTomorrow2026}. Dynamic contrast-enhanced magnetic resonance imaging (DCE-MRI) is used to screen women at elevated risk, characterize suspicious lesions, assess disease extent before treatment, and monitor response to neoadjuvant chemotherapy~\citep{mann2019}. Measuring a lesion's volume, shape, and contrast enhancement requires outlining its boundaries across successive slices. Deep learning (DL) can automate this labor-intensive step~\citep{hirsch2022, qiao2021three}, but the quality of the resulting masks depends in part on the consistency of the input DCE-MRI sequences supplied to the DL model.

Breast DCE-MRI shows how tissue enhancement changes over time. Patient motion between acquisitions can disrupt the spatial correspondence between volumes. For example, a location containing tumor tissue in one volume may contain surrounding breast tissue in another. Such misalignment can complicate the assessment of enhancement patterns and affect automated lesion segmentation~\citep{mattusch2023}. Variations in image intensity can further complicate the distinction between lesions and surrounding breast tissue.

Supervised DL requires DCE-MRI volumes paired with expert segmentation masks. Given the time required for manual annotation, publicly available datasets with expert masks provide a practical starting point for developing breast DCE-MRI segmentation models~\citep{garrucho2025}. However, scanners and acquisition protocols may differ across hospitals. Differences in spatial resolution, image contrast, and the timing of post-contrast acquisitions can affect the appearance of lesions and their observed enhancement patterns. This domain shift can reduce segmentation accuracy at hospitals absent from training, even when the training data come from various sites~\citep{alanazi2026}. Expert masks can guide adaptation at the receiving hospital~\citep{huang2025}, but obtaining them requires additional local annotation. This raises the following question: \emph{Can a model trained on publicly available data adapt to a new hospital using only unlabeled DCE-MRI examinations?}

To address this aim, we propose an unsupervised domain adaptation method based on confidence-filtered pseudo-label self-training. Figure~\ref{fig:1} illustrates the proposed segmentation pipeline at inference. We first train an nnU-Net on manually annotated DCE-MRI examinations from MAMA-MIA~\citep{garrucho2025,isensee2021}. The pretrained network then generates pseudo-labels for unlabeled examinations from two hospitals. We retain high-confidence predictions to fine-tune the network without requiring additional expert annotations.

 The main contributions of this paper are threefold.
\begin{enumerate}

    \item We develop a \textbf{\textit{multi-step preprocessing pipeline}} for breast DCE-MRI lesion segmentation that accounts for patient motion, intensity inhomogeneity, and spatial variation across examinations. We assess its effect on the alignment of DCE-MRI volumes and lesion segmentation in high- and low-motion examinations.

    \item We propose a \textbf{\textit{confidence-filtered self-training method}} for adapting a pretrained nnU-Net to breast DCE-MRI examinations from two hospitals without requiring additional expert annotations for training. We examine how the choice of confidence threshold affects the selection of pseudo-labels.

    \item We compare \textbf{\textit{hospital-specific and pooled self-training}} and their mean-logit ensemble against the pretrained model. Starting from the same pretrained weights, we investigate how the choice of local training data affects segmentation within and across hospitals with different scanners and acquisition protocols.

\end{enumerate}

The remainder of this paper is organized as follows. Section~\ref{sec:related} reviews related work on DCE-MRI preprocessing, breast lesion segmentation, and self-training. Section~\ref{sec:method} describes the datasets, methods, and evaluation metrics. Section~\ref{sec:results} presents the results, and Section~\ref{sec:discussion} discusses their interpretation and limitations. Finally, Section~\ref{sec:conclusion} summarizes the main findings and presents future directions.

\section{Related work}
\label{sec:related}

In this section, we review literature with respect to three aspects of automated breast lesion segmentation in DCE-MRI. We first discuss preprocessing and motion correction, then examine how DL models transfer between hospitals, and finally review domain adaptation methods using unlabeled examinations.

\subsection{Preprocessing in breast DCE-MRI}
Image preprocessing plays an important role in medical image segmentation~\citep{litjens2017survey,kanwal2022devil}. Depending on the imaging modality, preprocessing may involve the detection or removal of artifacts that interfere with automated image analysis~\citep{barnes2025advancement,kanwal2024you}. Co-registration in breast DCE-MRI needs to correct for patient motion while accounting for various changes in signal after contrast administration~\citep{nilsen2014associations}. Rueckert \etal~\citep{rueckert1999} combined an affine transformation for overall alignment with a deformable B-spline transformation for local displacement. Nonrigid registration can, however, alter the apparent volume of enhancing structures, complicating the distinction between motion-related signal changes and contrast enhancement. Rohlfing \etal~\citep{rohlfing2003} introduced a volume-preserving constraint to limit this effect. More recently, Mattusch \etal~\citep{mattusch2023} used principal component analysis in a four-dimensional approach to distinguish motion-related variation from contrast enhancement across the examination. After co-registration, they observed fewer subtraction artifacts and lower uncertainty in perfusion estimates.

Aside from motion, bias-induced intensity inhomogeneities can also affect data and cue a DL model to incorrectly distinguish a lesion from surrounding tissue. N4 bias field correction reduces this shading by estimating a smoothly varying intensity field~\citep{tustison2010}. Schwarzhans \etal~\citep{schwarzhans2026mamamiaai} generally estimated this field from the pre-contrast sequence and applied the same correction across the examination. For the MAMA-MIA segmentation benchmark, Garrucho \etal~\citep{garrucho2025} used isotropic resampling to represent lesion boundaries at a common voxel spacing and z-score normalization to put intensities on a comparable scale. Because motion, shading, and voxel spacing vary across examinations, a configurable pipeline would allow individual steps to be selected according to the scan. For lesion segmentation, the remaining issue is how these corrections, when applied together, affect agreement between the predicted masks and expert annotations.

\subsection{Cross-hospital lesion segmentation}
Breast lesion segmentation models use both the appearance of a lesion and its enhancement across DCE-MRI sequences. Hirsch \etal~\citep{hirsch2022} used a three-dimensional U-Net to combine information from early contrast uptake and later enhancement changes. They evaluated the predicted boundaries against expert annotations on two-dimensional sections. Across 250 breast cancers, the four radiologists achieved median Dice scores ranging from 0.69 to 0.84 against reference masks derived from the other three radiologists~\citep{hirsch2022}. Frameworks such as nnU-Net provide a way to configure preprocessing, network architecture, and training for different segmentation tasks~\citep{isensee2021}. Gao \etal~\citep{gao2026mamba} combined multiple DCE-MRI sequences with an anatomical breast mask using cross-modal attention and used axial attention to capture spatial context in three dimensions. However, attention scales quadratically and can be computationally intensive with multiple sequences. More recently, Kosugi \etal~\citep{kosugi2026} combined early post-contrast and subtraction inputs in a transformer-based model with temporal attention to highlight non-mass enhancement. However, their evaluation used data from a single institution, leaving open how well the model would transfer to hospitals with different acquisition protocols.

Public multicenter datasets with expert annotations, such as MAMA-MIA, make it possible to examine this transfer directly~\citep{garrucho2025}. In one study, mean Dice for a three-channel DL model fell from 0.695 on a mixed-center split to 0.442 when entire centers were held out for testing~\citep{alanazi2026}. Some predicted masks at the held-out centers had almost no overlap with the expert annotations~\citep{alanazi2026}. An affine transformation of the model inputs can help address cross-hospital differences when expert masks are available at the receiving hospital~\citep{huang2025}. This approach nonetheless depends on local annotation. When only unlabeled examinations are available for adaptation, it remains unclear whether fine-tuning separately at each hospital or pooling examinations across hospitals provides a better basis for local segmentation.

\subsection{Unsupervised domain adaptation}

Unsupervised domain adaptation uses unlabeled examinations from a new hospital to adapt a model previously trained on annotated data. In image classification, FixMatch selects high-confidence pseudo-labels and trains with consistency across augmented views~\citep{sohn2020fixmatch}. However, neural network confidence can be miscalibrated~\citep{guo2017}, and its reliability can change under dataset shift~\citep{ovadia2019shift}. In another work, deep ensembles were used to combine predictions from independently trained networks and studied for predictive uncertainty estimation~\citep{lakshminarayanan2017}. One practical approach to domain adaptation is to align the features extracted from the source and local examinations. In breast MRI, Kuang \etal~\citep{kuang2023} combined self-training with contrastive feature alignment to transfer a breast tissue segmentation model between cohorts of healthy volunteers and patients with invasive breast cancer. The method, however, uses annotated source images during adaptation, which can limit its use.
Liu \etal~\citep{liu2026faudanet} used frequency-aware contrastive learning to align features from source and target images, with experiments that included prostate MRI. This alignment requires images from both domains during adaptation.

For medical image segmentation, Bateson \etal~\citep{bateson2022sourcefree} investigated source-free adaptation using entropy minimization with anatomical priors and, in some settings, weak target labels. In multicenter brain, cardiac, and prostate MRI, Karani \etal~\citep{karani2021} adjusted intensity normalization for each new examination while keeping the segmentation network fixed. Several studies have also investigated how to improve the reliability of pseudo-labels during self-training. Chen \etal~\citep{chen2021dpl} used uncertainty estimates and class prototypes to reduce the influence of noisy pseudo-labels in fundus image segmentation. Wu \etal~\citep{wu2023uplsfda} generated multiple predictions for each examination and used their uncertainty to guide pseudo-label selection in cardiac and fetal MRI. Alternatively, Wang \etal~\citep{wang2021tent} proposed test-time adaptation through entropy minimization, which updates normalization parameters without explicitly generating pseudo-labels.

In breast DCE-MRI, Alalwany and Alsharif~\citep{alalwany2026adaswitch} combined confidence-filtered pseudo-labels with a small number of manually annotated examinations from each receiving center. Their evaluation used held-out centers from MAMA-MIA and required local expert annotations for adaptation. It remains unclear how effectively a pretrained model can adapt to external hospitals using only unlabeled DCE-MRI examinations.

We therefore propose \emph{a self-training method using confidence-filtered pseudo-labels} to adapt a pretrained nnU-Net to new local DCE-MRI examinations without manual annotations. We retain the source architecture and preprocessing strategy to compare hospital-specific and pooled domain adaptation under consistent model settings.

\section{Materials and methods}
\label{sec:method}
In this section, we describe both the open and proprietary datasets used for pretraining and self-training. We then explain our preprocessing steps, the self-training methodology using confidence-filtered pseudo-labels, postprocessing, and how the predicted lesion masks were evaluated against expert annotations.

\begin{figure*}[!t]
\centering
\includegraphics[width=0.94\linewidth]{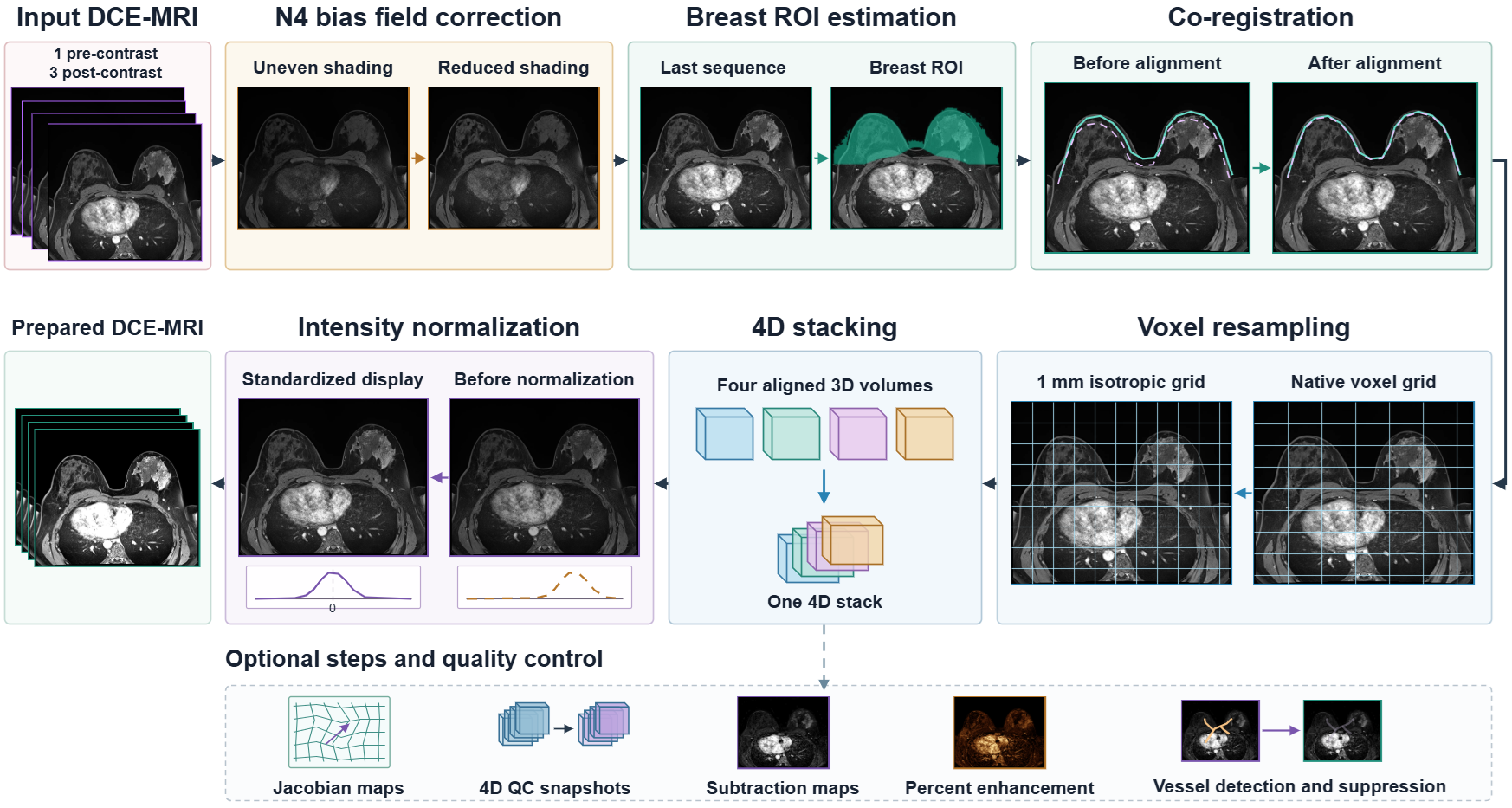}
\caption{\textbf{An overview of the multi-step breast DCE-MRI preprocessing pipeline.}
\textbf{Input:} Each examination contributes one pre-contrast and three selected post-contrast sequences.
\textbf{Bias field correction:} N4 estimates a shared field from the pre-contrast sequence.
\textbf{Breast ROI estimation and co-registration:} The original fourth (last) sequence is used to estimate the breast ROI and serves as the baseline for co-registering the first three sequences.
\textbf{Resampling, stacking, and normalization:} The four volumes are resampled to 1~mm isotropic spacing, stacked, and intensity-normalized to produce four model input channels.
\textbf{Optional steps:} Subtraction maps, percent-enhancement maps, Jacobian maps, and 4D quality-control snapshots can be generated separately. Vessel detection uses early post-contrast subtraction, and vessel suppression was not used in this work.}
\label{fig:2}
\end{figure*}

\subsection{Datasets}
\label{sec:dataset}
\textbf{1. MAMA-MIA:} MAMA-MIA (\(\mathcal{D}_{\mathrm{Pre}}\)) is a public multicenter dataset of 1,506 pretreatment T1-weighted breast DCE-MRI examinations with expert lesion annotations. The examinations were drawn from four collections in The Cancer Imaging Archive (I-SPY1, I-SPY2, Duke Breast Cancer MRI, and NACT-Pilot)~\citep{garrucho2025}. I-SPY1 and NACT-Pilot used sagittal imaging at 1.5~T, and I-SPY2 and Duke used axial imaging at 1.5 and 3~T. The collections included scanners from GE, Siemens, and Philips. In the published collections, the mean gaps between successive volumes from the pre-contrast acquisition through the third post-contrast acquisition were 145, 92, and 92~s for I-SPY2, and 241, 124, and 114~s for Duke. These gaps were longer in I-SPY1 (390, 284, and 324~s) and NACT-Pilot (442, 362, and 314~s)~\citep{garrucho2025}. To obtain a four-volume input, we retained the pre-contrast volume and the first three post-contrast volumes. This criterion excluded 205 examinations that contained only three volumes, leaving 1,069 for training and validation and 232 for testing. In the retained dataset, native voxel spacing ranged from 0.31 to 1.41~mm in-plane and from 0.8 to 3.0~mm along the slice axis. We trained nnU-Net on MAMA-MIA as the first pre-training step.

\textbf{2. Hospital H1:} We used 163 breast DCE-MRI examinations from the Norwegian Radium Hospital, Oslo University Hospital, Norway (\(\mathcal{D}_{\mathrm{H1}}\)). The hospital is referred to as H1 throughout the paper. At the examination level, 143 were assigned to training, 10 to validation, and 10 to testing. The training set also included examinations acquired as part of breast cancer screening. We used pseudo-labels for training and validation, obtained using the pretrained model. The test set with expert lesion annotations was used for evaluation. The test examinations were acquired using a 3~T Siemens MAGNETOM Vida with a native voxel spacing of \(0.625 \times 0.625 \times 2.0\)~mm. From the 11 DCE-MRI acquisitions, indexed from 0 in acquisition order, we selected volumes 0, 3, 5, and 9 to keep the mean intervals between acquisitions similar to those in MAMA-MIA. Volume 0 served as the pre-contrast reference. We selected volume 3 to capture the expected peak in enhancement and volumes 5 and 9 to sample later enhancement, including potential washout. For the ten test examinations with verified timing records, the median start times of volumes 3, 5, and 9 were approximately 103, 226, and 287~s after the start of volume 0, respectively.

\textbf{3. Hospital H2:} We used 113 breast DCE-MRI examinations from Østfold Hospital, Norway (\(\mathcal{D}_{\mathrm{H2}}\)). The hospital is referred to as H2 throughout the paper. The dataset was divided into 93 training, 10 validation, and 10 test examinations. We used pseudo-labels for training and validation and three-dimensional expert lesion annotations for testing. The test examinations were acquired using a 1.5~T Siemens MAGNETOM Sola with a native voxel spacing of \(0.9375 \times 0.9375 \times 2.0\)~mm. From the eight DCE-MRI acquisitions, indexed from 0 in acquisition order, we selected volumes 0, 2, 5, and 7. As at H1, volume 0 served as the pre-contrast reference. We selected volume 2 to capture the expected peak in enhancement and volumes 5 and 7 to sample later enhancement and potential washout. Across the ten test examinations, the median start times of volumes 2, 5, and 7 were approximately 125, 218, and 279~s after the start of volume 0, respectively.

\begin{figure*}[!t]
\centering
\includegraphics[width=0.88\linewidth]{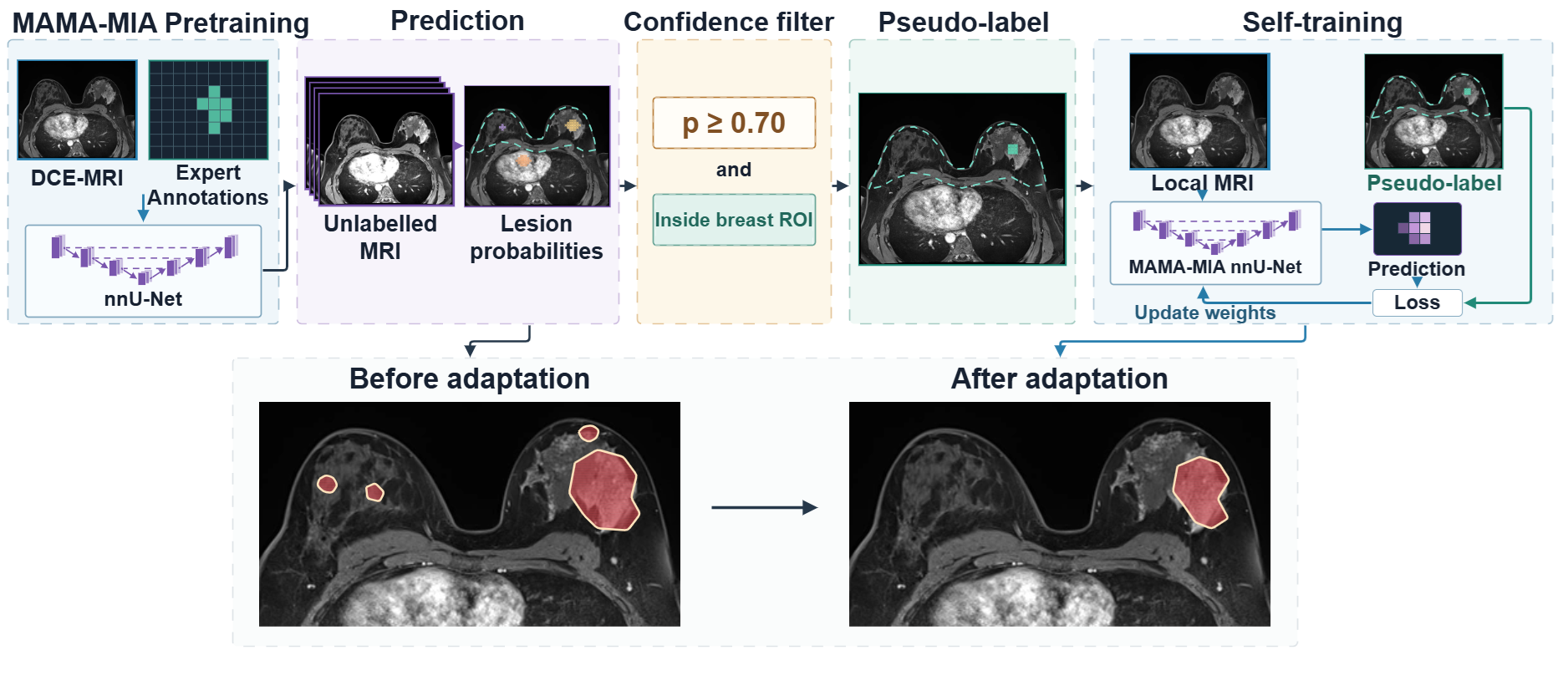}
\caption{\textbf{Confidence-filtered self-training procedure for breast DCE-MRI lesion segmentation.}
\textbf{Pretraining and prediction:} An nnU-Net pretrained on MAMA-MIA predicts lesion probabilities on new unlabeled local examinations.
\textbf{Confidence filtering:} Voxels with $p\geq0.70$ inside the breast ROI are assigned to foreground in the pseudo-label. All other voxels are assigned to background.
\textbf{Self-training:} The pretrained network predicts on local MRI examinations, compares its predictions with the corresponding confidence-filtered pseudo-labels, and updates its weights to minimize the loss. The same pseudo-labels are reused across epochs.
\textbf{Before and after adaptation:} Red lesion masks on the same MRI slice illustrate how lesion boundaries improve and false positives decrease after adaptation.}
\label{fig:3}
\end{figure*}

\subsection{MRI preprocessing}
\label{sec:preprocess}

We applied the same preprocessing pipeline to all three datasets (Figure~\ref{fig:2}). For each examination, we denote the pre-contrast volume by \(V_0\) and the three selected post-contrast volumes by \(V_1\), \(V_2\), and \(V_3\) in acquisition order. We estimated the N4 bias field from \(V_0\) and applied the same correction to all four volumes. Using the breast region of interest (ROI) estimated from the original \(V_3\), we registered the first three bias-corrected volumes to the fourth. Later, we resampled the aligned volumes to 1~mm isotropic spacing, stacked them in acquisition order, and normalized them using a single mean and standard deviation across the four volumes. Appendix~\ref{app:preprocessing} describes the full procedure, including the algorithm for breast ROI estimation.

\subsection{Self-training methodology}
\label{sec:selftraining} After MRI preprocessing, the four DCE-MRI volumes are used as input to the segmentation model shown in Figure~\ref{fig:1}. We first train the nnU-Net on annotated DCE-MRI examinations from MAMA-MIA. Then,
we apply the pretrained network to unlabeled examinations from the local hospitals to obtain lesion probabilities. Confidence filtering uses the predicted probabilities to retain lesion voxels and form a confidence-filtered binary pseudo-label mask. Starting from the same pretrained weights, we fine-tune the network using these masks as targets, and calculate the loss. Figure~\ref{fig:3} and Algorithm~\ref{alg:selftraining} summarize this self-training procedure.

\textbf{Initialization and pre-training:} We randomly initialized the weights of a 3D nnU-Net~\citep{isensee2021} and denote the initial weights by \(\theta_{\mathrm{rand}}\). We pre-trained the network on the preprocessed four-volume DCE-MRI inputs from MAMA-MIA, \(\mathcal{D}_{\mathrm{Pre}}\), using the corresponding expert lesion masks as voxel-wise labels~\citep{garrucho2025}. For an image patch \(U\) with an expert mask \(Y\), we updated the network weights \(\theta\) by backpropagating the supervised segmentation loss \(\ell_{\mathrm{Pre}}(f_\theta(U),Y)\). We selected the checkpoint with the highest mean Dice in the validation set and denote its learned weights by \(\theta_0\). These weights define the source model used to generate lesion probabilities and initialize the network for self-training.
\begin{equation}
    \theta_{\mathrm{rand}}
    \xrightarrow{\text{supervised pre-training}}
    \theta_0,
    \qquad
    \theta^{(0)}=\theta_0.
    \label{eq:st-initialization}
\end{equation}
\begin{algorithm}[!t]
\caption{Confidence-filtered self-training procedure}
\label{alg:selftraining}
\small\raggedright
\begin{algorithmic}
\Require Pretrained weights \(\theta_0\), dilated breast mask \(B_i\), and confidence threshold \(\tau=0.70\)
\Ensure Selected adapted weights \(\theta^\star\)

\State Initialize the trainable weights \(\theta\) using Eq.~\eqref{eq:st-initialization}.
\For{each training or validation examination \(i\)}
    \State 1. Use the model \(f_{\theta_0}\) to obtain \(p_i^{(0)}\) using Eq.~\eqref{eq:source-probability}.
    \State 2. Form the hard pseudo-label \(\widehat{Y}_i^{(0)}\) using Eq.~\eqref{eq:initial-prediction}.
    \State 3. Select the confident lesion voxels \(\mathcal{A}_i\) using Eq.~\eqref{eq:accepted-voxels}.
    \State 4.  Store the binary pseudo-label mask \(\widetilde{Y}_i\) using Eq.~\eqref{eq:pseudo}.
\EndFor

\State Set \(L_{\mathrm{best}}\gets+\infty\) and the early-stopping counter \(r\gets0\).
\State Use a five-epoch warm-up to \(10^{-5}\), followed by cosine decay.
\For{epoch \(e=1,\ldots,150\)}
    \For{each training examination \(i\) in shuffled order}
        \State \textbf{1.} Sample and augment a matched image and pseudo-label patch \((U,y)\).
        \State \textbf{2.} Predict lesion probabilities \(q_\theta\). For a patch with foreground, compute the Tversky loss using Eqs.~\eqref{eq:tversky} \& ~\eqref{eq:tverskyloss}.
        \State \textbf{3.} Compute \(\mathcal{L}(\theta;U,y)\) using Eq.~\eqref{eq:loss} and backpropagate to update \(\theta\) with the configured optimizer.

        \State \textbf{4.} Compute \(L_{\mathrm{val}}\) as the mean of Eq.~\eqref{eq:loss}.
    \If{\(r\)}
        \If{\(L_{\mathrm{val}}<L_{\mathrm{best}}-5\times10^{-4}\)}
            \State Save \(\theta^\star\gets\theta\), set \(L_{\mathrm{best}}\gets L_{\mathrm{val}}\), and reset \(r\gets0\).
        \Else
            \State Increment \(r\). Stop if \(r=15\).
        \EndIf
    \EndIf
    \EndFor

\EndFor
\State \Return \(\theta^\star\)
\end{algorithmic}
\end{algorithm}

\textbf{Generating pseudo-labels:} We ran inference with the pretrained network \(f_{\theta_0}\) on the local DCE-MRIs from \(\mathcal{D}_{\mathrm{H1}}\) and \(\mathcal{D}_{\mathrm{H2}}\) (as described in Section~\ref{sec:dataset}). Let \(\widehat{\mathbf{X}}_i\) denote the four prepared volumes for examination \(i\), and let \(\Omega_i\) be their common voxel grid. We kept \(\theta_0\) fixed and obtained one lesion probability map per examination without test-time augmentation. At voxel \(\mathbf{x}\in\Omega_i\), the network produced logits \(z^{(0)}_{i,0}(\mathbf{x})\) for background and \(z^{(0)}_{i,1}(\mathbf{x})\) for lesion. We computed the lesion probability using softmax,
\begin{equation}
    p_i^{(0)}(\mathbf{x}) =
    \frac{\exp\!\left(z^{(0)}_{i,1}(\mathbf{x})\right)}
    {\exp\!\left(z^{(0)}_{i,0}(\mathbf{x})\right)
    + \exp\!\left(z^{(0)}_{i,1}(\mathbf{x})\right)}.
    \label{eq:source-probability}
\end{equation}

The prediction assigns each voxel to the class with the larger logit,
\begin{equation}
    \widehat{Y}^{(0)}_i(\mathbf{x})
    = \operatorname*{arg\,max}_{c\in\{0,1\}}
      z^{(0)}_{i,c}(\mathbf{x}).
    \label{eq:initial-prediction}
\end{equation}
We retained the continuous probability map for the subsequent confidence-filtering step. Where needed, we reordered its spatial axes to match the reference image grid. We also binarized the supplied breast mask and dilated it with a \(5\times5\times5\)-voxel structuring element to define the breast region \(B_i\) used in that step.

\textbf{Confidence filtering and pseudo-label formation:} The hard pseudo-label \(\widehat{Y}_i^{(0)}\) from Equation~\eqref{eq:initial-prediction} identifies candidate lesion voxels. We then use the corresponding probability map \(p_i^{(0)}\) from Equation~\eqref{eq:source-probability} to assess their confidence. A candidate passes the filter if it lies within the dilated breast region \(B_i\) and its lesion probability reaches the confidence threshold \(\tau=0.70\). This threshold selects lesion candidates for self-training and is different from the inference threshold (as shown in Figure~\ref{fig:1}) used to produce the segmentation mask. The retained set for examination \(i\) is
\begin{equation}
    \mathcal{A}_i =
    \left\{
        \mathbf{x}\in B_i :
        \widehat{Y}_i^{(0)}(\mathbf{x})=1,\quad
        p_i^{(0)}(\mathbf{x})\geq\tau
    \right\}.
    \label{eq:accepted-voxels}
\end{equation}

We convert the accepted voxel set \(\mathcal{A}_i\) into a binary mask on the examination grid \(\Omega_i\),
\begin{equation}
    \widetilde{Y}_i(\mathbf{x}) =
    \begin{cases}
        1, & \mathbf{x}\in\mathcal{A}_i,\\
        0, & \mathbf{x}\in\Omega_i\setminus\mathcal{A}_i.
    \end{cases}
    \label{eq:pseudo}
\end{equation}
The predicted lesion probabilities are used to select confident lesion voxels, while the resulting binary pseudo-label mask \(\widetilde{Y}_i\) serves as the training target. We keep this mask fixed throughout self-training and use its corresponding crop when computing the patch loss.

\textbf{Patch-based self-training:} We initialized the trainable network with the pretrained weights \(\theta_0\) from Equation~\eqref{eq:st-initialization}. At each epoch, we shuffled the training examinations and sampled one patch per examination, choosing its location uniformly and using up to \(128\times128\times128\) voxels. We used a batch size of one and cropped the image and its pseudo-label mask at the same location. For augmentation, we applied the same axial flip (probability 0.5) or rotation by \(90^\circ\), \(180^\circ\), or \(270^\circ\) (probability 0.3) to the image and mask, and added zero-mean Gaussian noise with a standard deviation of 0.01 to the normalized image with probability 0.2.

We used focal Tversky loss~\citep{abraham2019} to measure how well the predicted lesion overlapped the pseudo-label. For an image patch \(U\), let \(\mathcal{P}\) be its voxel set, \(y(\mathbf{x})\) the binary pseudo-label, and \(q_\theta(\mathbf{x})\) the predicted lesion probability. We used these probabilities to measure three quantities across the patch: overlap with the lesion target, predicted lesion outside the target, and lesion target missed by the prediction.
\[
\begin{aligned}
    \mathrm{TP}_s &= \sum_{\mathbf{x}\in\mathcal{P}}
        q_\theta(\mathbf{x})y(\mathbf{x}),\\
    \mathrm{FP}_s &= \sum_{\mathbf{x}\in\mathcal{P}}
        q_\theta(\mathbf{x})[1-y(\mathbf{x})],\\
    \mathrm{FN}_s &= \sum_{\mathbf{x}\in\mathcal{P}}
        [1-q_\theta(\mathbf{x})]y(\mathbf{x}).
\end{aligned}
\]
The Tversky index combines these quantities into an overlap score. Here, \(\alpha\) and \(\beta\) weight false positives and false negatives, respectively. We set \(\alpha=\beta=0.5\), giving both error types equal weight, and added 1 to the numerator and denominator for stability.
\begin{equation}
    \mathrm{TI} =
    \frac{\mathrm{TP}_s+1}
         {\mathrm{TP}_s+\alpha\mathrm{FP}_s+\beta\mathrm{FN}_s+1}.
    \label{eq:tversky}
\end{equation}
The focal term transforms the overlap error \(1-\mathrm{TI}\) into a loss. We applied a lower bound of \(10^{-6}\) before raising it to the power \(1/\gamma\), with \(\gamma=4/3\).
\begin{equation}
    \mathcal{L}_{\mathrm{FTL}}
    = \bigl[\max(1-\mathrm{TI},10^{-6})\bigr]^{1/\gamma}.
\label{eq:tverskyloss}
\end{equation}

We combined focal Tversky loss with mean voxel-wise cross-entropy, \(\mathcal{L}_{\mathrm{CE}}\), to supervise both lesion overlap and voxel classification. When a patch did not contain pseudo-labeled lesion voxels, cross-entropy still provided a training signal for the background class. With \(n_{\mathrm{fg}}\) denoting the number of lesion voxels in the pseudo-label patch, the loss used for the weight update was
\begin{equation}
    \mathcal{L}(\theta;U,y)=
    \begin{cases}
        \tfrac12\mathcal{L}_{\mathrm{FTL}}
        +\tfrac12\mathcal{L}_{\mathrm{CE}}, & n_{\mathrm{fg}}>0,\\
        \tfrac12\mathcal{L}_{\mathrm{CE}}, & n_{\mathrm{fg}}=0.
    \end{cases}
    \label{eq:loss}
\end{equation}

\begin{table*}[!t]
\centering
\caption{\textbf{Training hyperparameter selection.} Final parameters used for MAMA-MIA pre-training and confidence-filtered self-training experiments.}
\label{tab:1}
\small
\renewcommand{\arraystretch}{1.1}
\begin{tabularx}{\linewidth}{@{}l >{\raggedright\arraybackslash}p{0.30\linewidth}@{\hspace{0.6em}}>{\raggedright\arraybackslash}X@{}}
\toprule
\textbf{Parameter} & \textbf{MAMA-MIA pre-training} & \textbf{Self-training} \\
\midrule
Patch size (voxels) & \(128^3\) & Up to \(128^3\) \\
Batch size & \(2\) & \(1\) \\
Optimizer & SGD with Nesterov momentum \(0.99\) & [Adam, SGD, AdamW] \\
Learning rate & \(0.01\) initially & \(10^{-5}\) at the end of warm-up \\
Learning-rate schedule & Polynomial decay & Warm-up over five epochs, followed by cosine decay \\
Weight decay & \(3\times10^{-5}\) & \(10^{-4}\) \\
Loss & Dice and cross-entropy & \(0.5\,\mathcal{L}_{\mathrm{CE}}\) on all patches, plus \(0.5\,\mathcal{L}_{\mathrm{FTL}}\) on patches containing lesion voxels (Eq.~\eqref{eq:loss}), with \(\alpha=\beta=0.5\) and \(\gamma=4/3\) \\
Training duration & \(100\) epochs & Up to \(150\) epochs \\
Early stopping & Fixed training duration & \(15\) epochs patience, with a validation loss improvement of \(5\times10^{-4}\) \\
\bottomrule
\end{tabularx}
\end{table*}

\subsection{Postprocessing}
\label{sec:postprocess}

Figure~\ref{fig:1} shows the postprocessing steps used to turn the model's voxel-wise lesion probabilities into a mask on the native MRI grid. After self-training was complete, we used the models for inference. We binarized the model's lesion probability map using a threshold of \(p\geq0.50\) to obtain the segmentation mask. We extracted three-dimensional foreground components using six-connectivity.
This inference threshold is separate from the \(0.70\) confidence threshold used earlier to select pseudo-label voxels at the self-training stage. To reduce false positives, we reused the breast ROI estimated during MRI preprocessing (Algorithm~\ref{alg:breast-roi}) and dilated it by two voxels on the model grid. For each component \(C\), we calculated the fraction of its voxels inside the dilated ROI \(B^+\) as
\begin{equation}
    r(C)=\frac{|C\cap B^+|}{|C|}.
    \label{eq:post-breast-overlap}
\end{equation}
We retained each component in full if at least 1\% of its voxels overlapped the dilated ROI. This preserves its predicted extent near the breast boundary. We removed components smaller than \(8~\mathrm{mm}^3\) and mapped the mask to the native MRI grid using nearest-neighbor interpolation. Finally, we reapplied the same volume cutoff on the native grid so that the final lesion mask met the minimum size criterion.

\subsection{Implementation details}
\label{sec:parameters}

The preprocessing pipeline converted the DICOM Dixon series to NIfTI using the \texttt{dcm2niix} package~\citep{li2016dcm2niix}. ANTsPy was used to perform N4 bias field correction and co-registration\footnote{\url{https://github.com/ANTsX/ANTsPy}}, and the SimpleITK library was used to resample the volumes using B-spline interpolation~\citep{lowekamp2013simpleitk}. SciPy provided the morphological operations for breast ROI extraction\footnote{\url{https://scipy.org/}}, while NiBabel handled NIfTI files and their spatial metadata\footnote{\url{https://nipy.org/nibabel/}}.

We pre-trained the full-resolution 3D nnU-Net~\citep{isensee2021} on the expert-annotated MAMA-MIA examinations using an NVIDIA GeForce RTX 4090. Pre-training combined Dice and cross-entropy losses with deep supervision. We optimized the network using stochastic gradient descent with Nesterov momentum and polynomial learning-rate decay.

We implemented self-training in PyTorch~\citep{paszke2019} and initialized the network with the pretrained weights \(\theta_0\) (as explained in Algorithm~\ref{alg:selftraining}). At each epoch, we sampled one random patch per training examination and monitored the loss on a fixed central patch from each validation examination. The final configuration used a peak learning rate of \(10^{-5}\), a pseudo-label confidence cutoff of \(0.70\), and equal weights for focal Tversky loss and cross-entropy. Table~\ref{tab:1} summarizes the parameters for both training stages. We independently pretrained five baseline models. For each self-training setting, we ran training five times from the same pretrained weights, varying only the random seed to report results in the next section.

\begin{table}[!b]
\centering
\caption{\textbf{Image alignment and lesion segmentation on MAMA-MIA before and after image preprocessing.} Values are averages across examinations. Bold indicates the higher value in each row.}
\label{tab:2}
\setlength{\tabcolsep}{5pt}
\renewcommand{\arraystretch}{1.12}
\begin{tabularx}{\columnwidth}{@{}Xcc@{}}
\toprule
\textbf{Metric} & \multicolumn{2}{c}{\textbf{Image preprocessing}} \\
\cmidrule(lr){2-3}
& \textbf{Before} & \textbf{After} \\
\midrule
\multicolumn{3}{@{}l}{\textbf{MAMA-MIA test set} (\(n=232\))} \\
\midrule
NMI & 1.1649 & \textbf{1.1906} \\
\midrule
\multicolumn{3}{@{}l}{\textbf{High-motion group} (\(n=20\))} \\
\midrule
Dice & 0.4704 & \textbf{0.6734} \\
IoU  & 0.3403 & \textbf{0.5491} \\
\midrule
\multicolumn{3}{@{}l}{\textbf{Low-motion group} (\(n=20\))} \\
\midrule
Dice & 0.7944 & \textbf{0.8224} \\
IoU  & 0.695  & \textbf{0.711} \\
\bottomrule
\end{tabularx}
\end{table}

\subsection{Evaluation metrics}
\label{sec:metrics}

We evaluated lesion overlap on the test subsets of \(\mathcal{D}_{\mathrm{H1}}\) and \(\mathcal{D}_{\mathrm{H2}}\). Each subset contained 10 examinations, giving a total of 20 test examinations. For each examination, we compared the predicted lesion mask with the full expert annotation on the same voxel grid. Let \(\mathrm{TP}\), \(\mathrm{FP}\), and \(\mathrm{FN}\) denote the numbers of true-positive, false-positive, and false-negative lesion voxels, respectively. We used these counts to calculate the Dice similarity coefficient and intersection over union (IoU)~\citep{taha2015segmentation}.

\begin{equation}
\begin{aligned}
\mathrm{Dice} &= \frac{2\,\mathrm{TP}}{2\,\mathrm{TP}+\mathrm{FP}+\mathrm{FN}},\\[3pt]
\mathrm{IoU} &= \frac{\mathrm{TP}}{\mathrm{TP}+\mathrm{FP}+\mathrm{FN}}.
\end{aligned}
\label{eq:overlap}
\end{equation}

Voxel precision, \(\mathrm{TP}/(\mathrm{TP}+\mathrm{FP})\), measures the proportion of predicted lesion voxels that agree with the expert annotation. Voxel recall, \(\mathrm{TP}/(\mathrm{TP}+\mathrm{FN})\), measures the proportion of annotated lesion voxels recovered by the model. We calculated each score per examination and reported the mean across the combined test set and within each hospital's test subset.

\begin{table*}[!t]
\centering
\caption{\textbf{The results from self-training.} Lesion segmentation on the test sets. Scores are calculated against expert annotations at a fixed probability cutoff of \(0.50\). Dice and IoU values are the mean \(\pm\) standard deviation of the five run-specific mean scores, each computed across the relevant test examinations.  Bold indicates the highest mean or relative gain in each column.}
\label{tab:3}
\small
\setlength{\tabcolsep}{5pt}
\renewcommand{\arraystretch}{1.15}
\begin{tabular*}{\linewidth}{@{\extracolsep{\fill}}lccccc@{}}
\toprule
 & \multicolumn{3}{c}{\textbf{Dice}} & \textbf{IoU} & \textbf{Relative Dice} \\
\cmidrule(lr){2-4}\cmidrule(lr){5-5}\cmidrule(lr){6-6}
\textbf{Model} &
\shortstack{\textbf{Overall}\\\((n=20)\)} &
\shortstack{$\mathcal{D}_{\mathrm{H1}}$ \\ (n=10)} &
\shortstack{$\mathcal{D}_{\mathrm{H2}}$\\ (n=10)} &
\shortstack{\textbf{Overall}\\\((n=20)\)} &
\shortstack{\textbf{change}\\\textbf{vs baseline (\%)}} \\
\midrule
Baseline & \(0.3637 \pm 0.1373\) & \(0.3835 \pm 0.1706\) & \(0.3440 \pm 0.0992\) & \(0.2312 \pm 0.1125\) & \textemdash \\
M1 & \(0.4190 \pm 0.1513\) & \(0.4626 \pm 0.1875\) & \(0.3754 \pm 0.0945\) & \(0.2768 \pm 0.1307\) & \(+15.18\) \\
M2 & \(0.3667 \pm 0.1379\) & \(0.3922 \pm 0.1765\) & \(0.3412 \pm 0.0868\) & \(0.2331 \pm 0.1072\) & \(+0.82\) \\
M3 & \(0.4128 \pm 0.1449\) & \(0.4496 \pm 0.1797\) & \(0.3760 \pm 0.0951\) & \(0.2708 \pm 0.1245\) & \(+13.49\) \\
Ensemble & \(\mathbf{0.4382} \pm 0.1447\) & \(\mathbf{0.4627} \pm 0.1819\) & \(\mathbf{0.4137} \pm 0.0990\) & \(\mathbf{0.2916} \pm 0.1256\) & \(\mathbf{+20.48}\) \\
\bottomrule
\end{tabular*}
\end{table*}

\begin{figure*}[!t]
\centering
\includegraphics[width=0.63\linewidth]{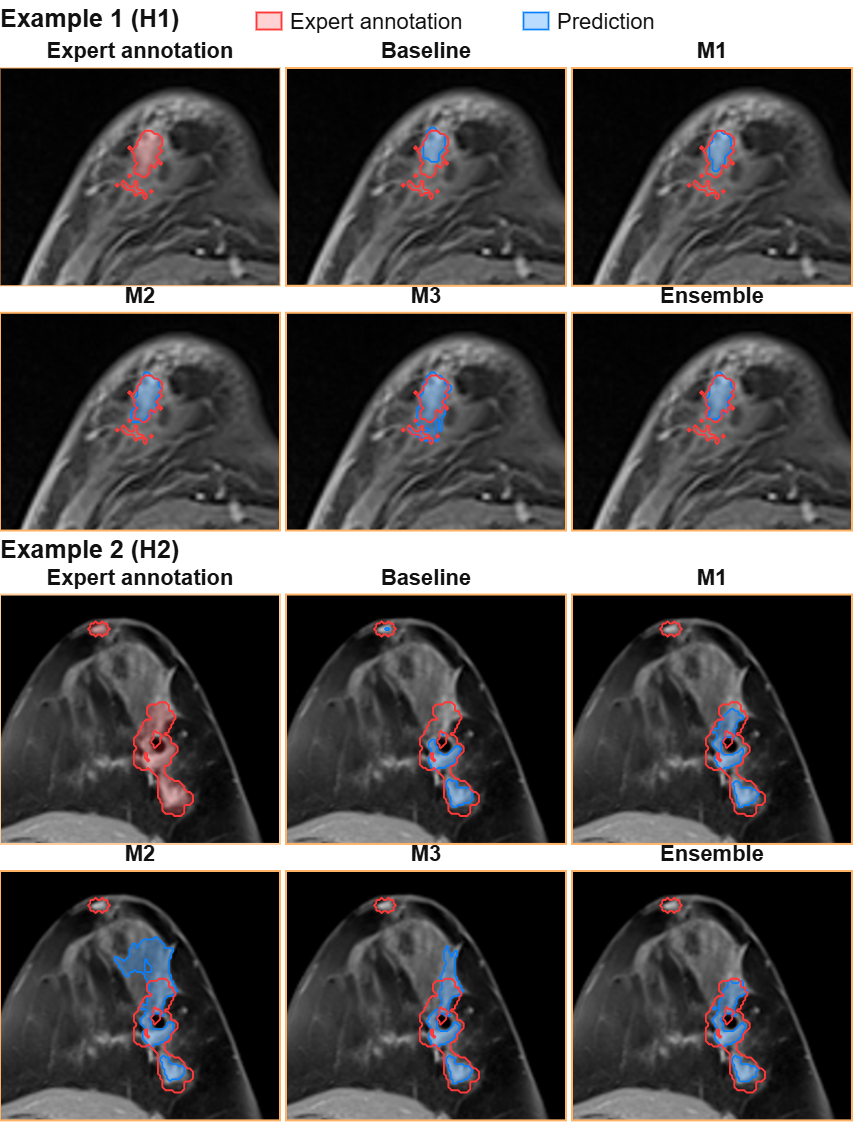}
\caption{\textbf{Lesion segmentation in two local test examinations.} Example 1 (from \(\mathcal{D}_{\mathrm{H1}}\)) appears in the upper block, and Example 2 (from \(\mathcal{D}_{\mathrm{H2}}\)) in the lower block. Each block shows the expert annotation and predictions from the baseline, M1, M2, M3, and the Ensemble on the same axial DCE-MRI slice. Red denotes the expert annotation and blue denotes the predicted mask.}
\label{fig:4}
\end{figure*}

We used binary predictive entropy to quantify uncertainty in the Ensemble prediction at each voxel~\citep{jungo2020uncertainty}. We linearly resampled the fused lesion probability onto the expert annotation grid. For a voxel with lesion probability \(p\) and background probability \(1-p\), we calculated
\[
H(p)=-p\log_2 p-(1-p)\log_2(1-p),
\]
with \(0\log_2 0=0\). Entropy reaches its maximum of 1 bit when lesion and background are equally probable (\(p=0.5\)) and approaches 0 bits as the prediction favors either class more strongly.

For the preprocessing analysis, we assessed alignment using normalized mutual information (NMI). For each examination in this analysis, we compared \(V_0\), \(V_1\), and \(V_2\) with the reference volume \(V_3\) using the same valid breast voxels before and after preprocessing.

\begin{equation}
\mathrm{NMI}(V_k,V_3) = \frac{H(V_k)+H(V_3)}{H(V_k,V_3)},
\qquad k \in \{0,1,2\},
\label{eq:eval-nmi}
\end{equation}

where \(H(V_k)\) and \(H(V_3)\) are the individual intensity entropies and \(H(V_k,V_3)\) is their joint entropy. We estimated these quantities using 100 histogram bins per intensity axis and averaged the three NMI values for each examination.

\begin{figure*}[!t]
\centering
\includegraphics[width=0.84\linewidth]{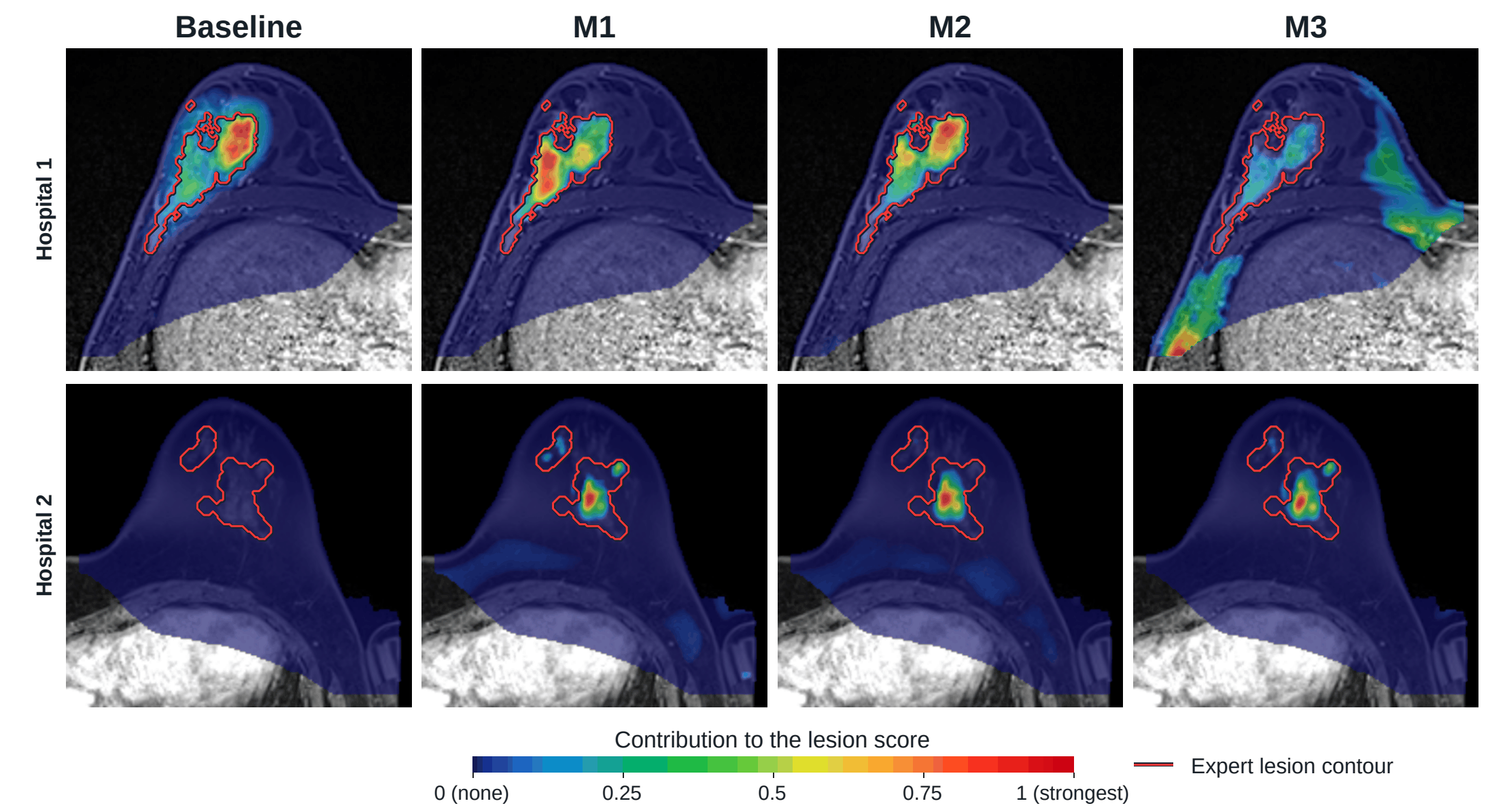}
\caption{\textbf{Grad-CAM maps of the baseline and self-trained models in two test examinations.} The red line marks the expert lesion contour. The color scale runs from zero positive attribution (blue) to the strongest positive attribution within the displayed breast for that model (red).}
\label{fig:5}
\end{figure*}

\section{Experiments and results}
\label{sec:results}

In this section, we present our experiments and results.
We first evaluated how preprocessing affected image alignment and lesion segmentation on MAMA-MIA (\(\mathcal{D}_{\mathrm{Pre}}\)). For the self-training comparisons, the nnU-Net pretrained on \(\mathcal{D}_{\mathrm{Pre}}\) is referred to as the \emph{Baseline}. We initialized three models with the Baseline weights and self-trained them using the proposed method in Section~\ref{sec:selftraining} on the training subsets of \(\mathcal{D}_{\mathrm{H1}}\) (M1), \(\mathcal{D}_{\mathrm{H2}}\) (M2), and both hospitals pooled $\mathcal{D}_{\mathrm{H1}} \bigcup \mathcal{D}_{\mathrm{H2}}$  (M3). We will refer to these three self-trained configurations as $M1$, $M2$, and $M3$ in the rest of this paper. The \emph{Ensemble} combined the predictions from M1, M2, and M3 by mean-logit fusion. We evaluate all the models on the same test set to assess their performance fairly within and across hospitals.

\subsection{Effect of the preprocessing pipeline}

We evaluate the image preprocessing pipeline on MAMA-MIA by measuring alignment across the DCE-MRI volumes and comparing lesion segmentation in two motion groups. We calculate the histogram-based NMI in Equation~\eqref{eq:eval-nmi} before and after image preprocessing on the test set. To evaluate motion compensation, we used a separate score on a scale from 0 to 1: the arithmetic-normalized mutual information between the pre-contrast volume \(V_0\) and the final selected post-contrast volume \(V_3\) within the breast mask. Scores below \(0.16\) identified candidates for the high-motion group, and scores above \(0.23\) identified candidates for the low-motion group. We selected 20 examinations per group after visual review.

NMI increases after image preprocessing in 201 of the 232 test examinations. Both motion groups show higher Dice and IoU after image preprocessing (see Table~\ref{tab:2}). The relative gain in mean Dice is \(43.2\%\) in the high-motion group and \(3.5\%\) in the low-motion group. IoU shows a similar pattern, with the largest gains in examinations with pronounced motion and smaller, consistent improvements in the low-motion group.

\begin{figure*}[!t]
\centering
\includegraphics[width=0.792\linewidth]{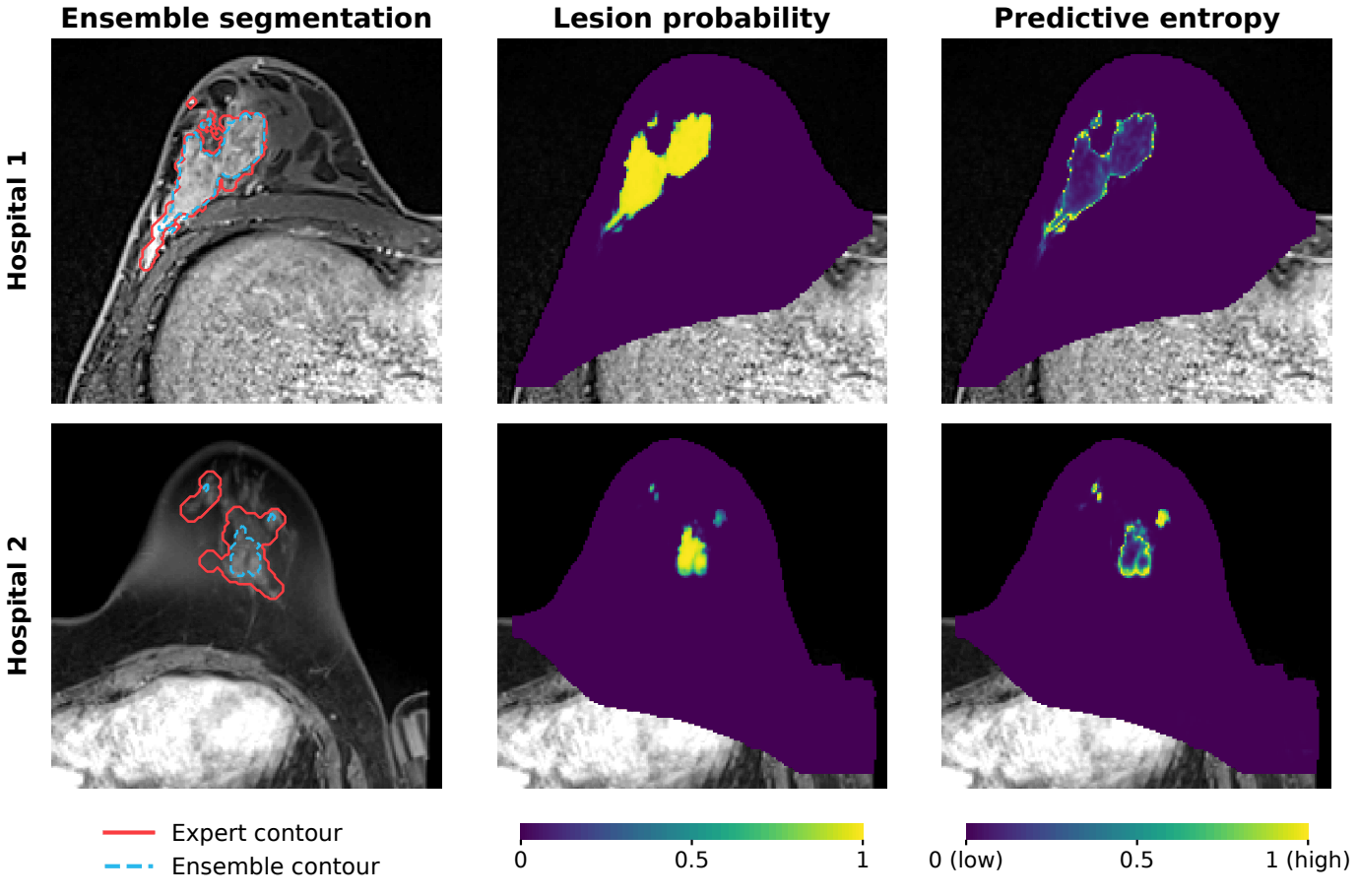}
\caption{\textbf{Ensemble segmentation and predictive entropy on the axial slices shown in Figure~\ref{fig:5}.} The two rows show one examination from each hospital (\(\mathcal{D}_{\mathrm{H1}}\) and \(\mathcal{D}_{\mathrm{H2}}\)). The left column overlays the expert contour (solid red) and the final Ensemble contour (dashed blue) on the MRI. The middle column shows the fused lesion probability before thresholding. The right column shows its binary entropy in bits, which is highest at a lesion probability of 0.5 and approaches zero as the probability approaches 0 or 1.}
\label{fig:6}
\end{figure*}

\begin{figure*}[p]
\centering
\includegraphics[width=0.81\linewidth]{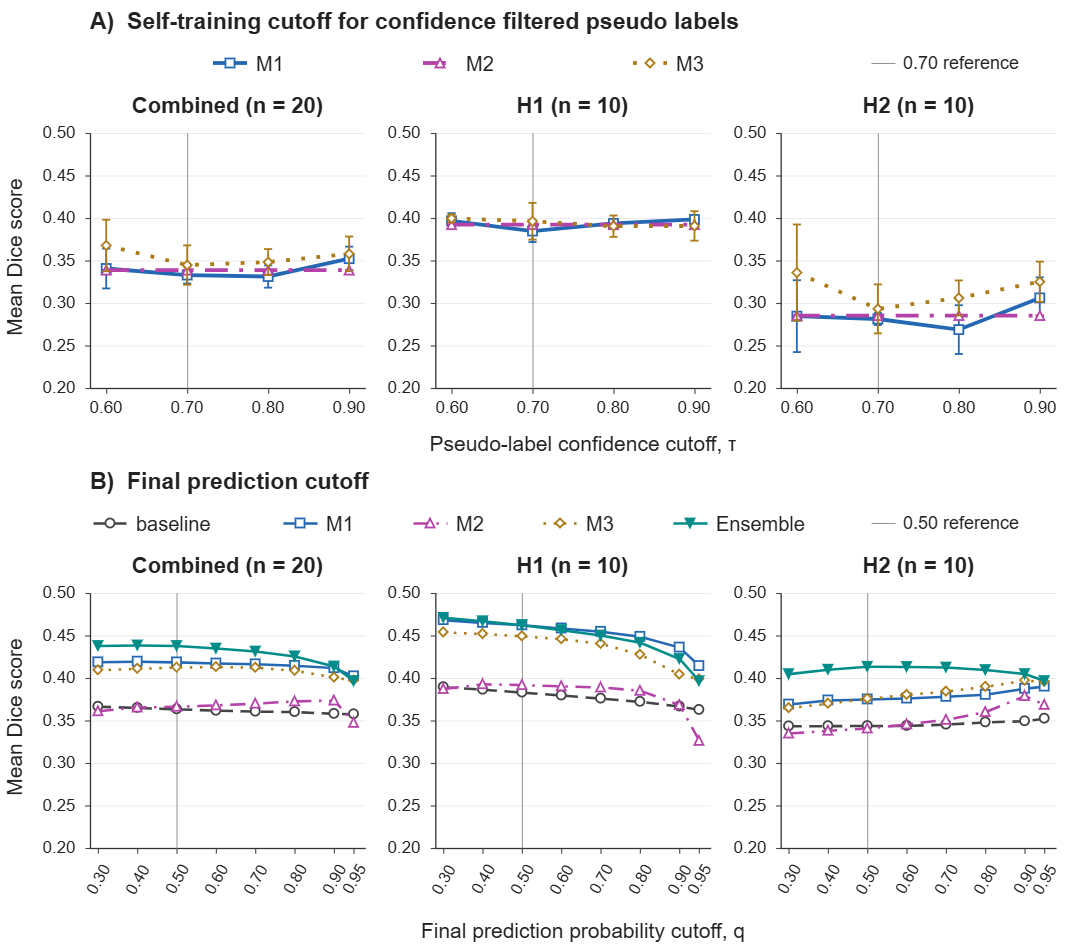}
\caption{\textbf{Sensitivity to cutoff selection during training and inference.} Columns show the combined test set, \(\mathcal{D}_{\mathrm{H1}}\), and \(\mathcal{D}_{\mathrm{H2}}\), separately. (A) Mean Dice across three self-trained models per pseudo-label confidence cutoff, with the prediction cutoff fixed at \(0.70\). (B) Mean Dice across examinations as the prediction cutoff varies. Error bars show the standard deviation across five trials in both (A) \& (B). }
\label{fig:7}
\end{figure*}

\begin{figure*}[p]
\centering
\includegraphics[width=0.94\linewidth]{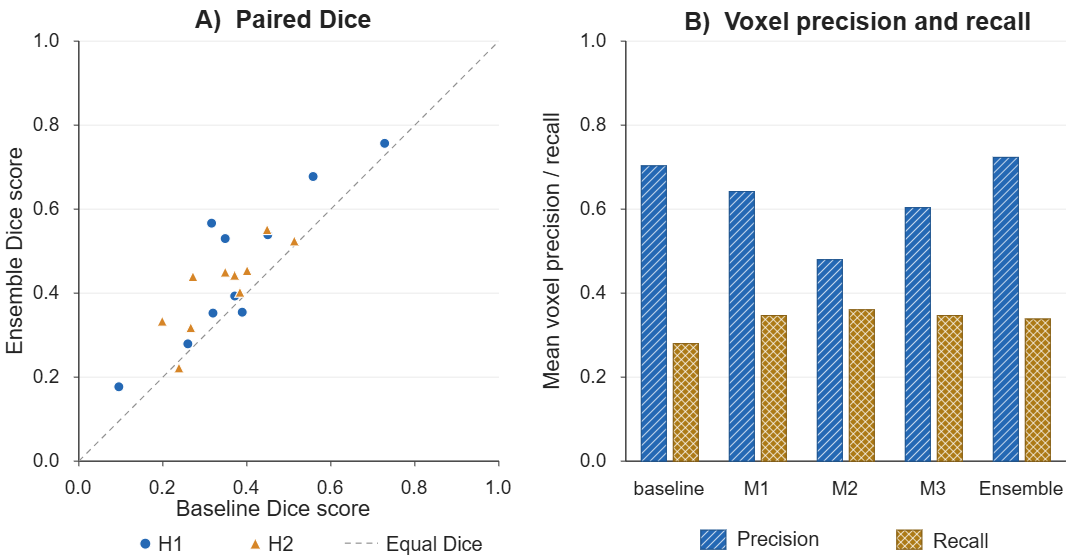}
\caption{\textbf{Paired Dice and voxel precision and recall at the \(0.50\) prediction cutoff.} (A) Baseline and Ensemble Dice for each examination. Blue circles denote H1, orange triangles denote H2, and the dashed line marks equal Dice. (B) Mean voxel precision and recall against the expert-annotated masks for the test set.}
\label{fig:8}
\end{figure*}

\begin{figure*}[!t]
\centering
\includegraphics[width=0.96\linewidth]{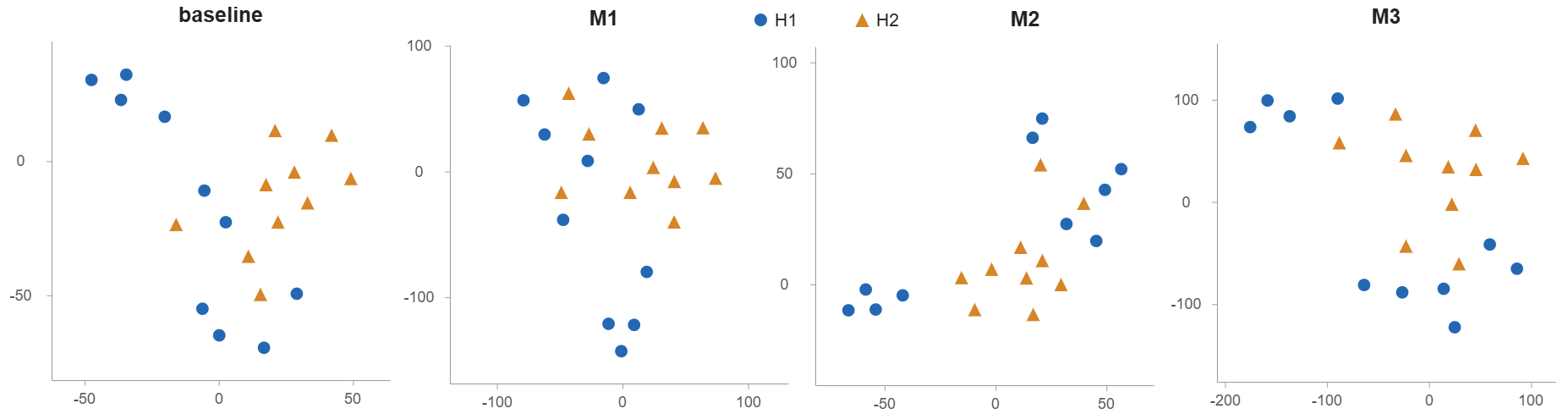}
\caption{\textbf{Feature representations and their separation grouped by the models.} Each panel shows a separate t-SNE projection of the same twenty test examinations. Blue circles denote H1 cases and orange triangles denote H2 cases.}
\label{fig:9}
\end{figure*}

\subsection{Self-training experiments}
The self-training experiments compare three models, pretrained on the MAMA-MIA dataset and domain-adapted using data from the local hospitals. M1 uses data from \(\mathcal{D}_{\mathrm{H1}}\), M2 uses DCE-MRIs from \(\mathcal{D}_{\mathrm{H2}}\), and M3 uses pooled training data from both hospitals to understand the impact of multi-center self-training.
We evaluated each trained model on the same 20 test examinations, all of which contained expert-annotated breast lesions. We calculated the mean score overall and separately for each hospital. Table~\ref{tab:3} summarizes performance on these test sets. Relative Dice gains are calculated from the overall means using the baseline as the reference. For M1, \(\mathcal{D}_{\mathrm{H1}}\) is in-domain and \(\mathcal{D}_{\mathrm{H2}}\) is out-of-domain. Likewise, for M2, the roles are reversed. Both hospitals are in-domain for M3.

M1 achieves the highest overall Dice and IoU among the individual models. Relative to the baseline, its overall mean Dice was approximately 15\% higher, and its mean Dice on the out-of-domain test set was 3.1 percentage points higher. M2 shows a different pattern. It improves slightly on the baseline at \(\mathcal{D}_{\mathrm{H1}}\), and scores slightly below it at \(\mathcal{D}_{\mathrm{H2}}\). The baseline and all three individual models achieve higher overall Dice at \(\mathcal{D}_{\mathrm{H1}}\) compared to \(\mathcal{D}_{\mathrm{H2}}\). As described in Section~\ref{sec:dataset}, the \(\mathcal{D}_{\mathrm{H1}}\) examinations are acquired at 3~T with finer in-plane resolution, while the \(\mathcal{D}_{\mathrm{H2}}\) examinations are acquired at 1.5~T.

Among the individual models, M3 has the highest mean Dice at H2, where it performs almost identically to M1 tested out-of-domain. The narrower gap between hospitals for M3 therefore comes mainly from lower Dice at \(\mathcal{D}_{\mathrm{H1}}\). In this comparison, M1 has the strongest overall performance among the individual models, and its improvement extends to both its in-domain and out-of-domain test sets. Dice measures agreement with the expert reference masks.

\subsection{Ensemble performance}

The Ensemble combines the lesion predictions from M1, M2, and M3 with equal weights. At each voxel, we average the lesion log-odds, convert the result to a probability, and apply the same \(0.50\) cutoff used for the individual predictions. The Ensemble achieves the highest overall Dice and IoU, with a \(20.48\%\) relative gain in mean Dice over the baseline (Table~\ref{tab:3}). Its Dice was higher than the baseline in 18 of 20 examinations. Its Dice at \(\mathcal{D}_{\mathrm{H1}}\) is close to that of M1. At \(\mathcal{D}_{\mathrm{H2}}\), it exceeds M3, the strongest individual model at that hospital, by 3.8 percentage points.

Figure~\ref{fig:4} shows segmentation results for two example test examinations. For each example, we show the axial slice on which the largest annotated lesion region has its greatest cross-sectional area. The slice, crop, and intensity window are identical across predictions within each example.

In the first example from \(\mathcal{D}_{\mathrm{H1}}\), the baseline heavily under-segments. The M1 \& M2 models  overlap with the annotated lesion, while the Ensemble covers most of the annotated lesion, and M3 extends further toward the smaller annotated region below it. In the second example from \(\mathcal{D}_{\mathrm{H2}}\), the baseline also substantially under-segments. The self-trained models M2 and M3 extend beyond the upper boundary of the main lesion. The Ensemble limits this extension while retaining higher coverage of the lower portion. The small lesion near the top of the second example is partially covered by the baseline and remains largely missed by the Ensemble. The two examples therefore show different contributions to the Dice gain. The Ensemble recovers more of the main lesion at \(\mathcal{D}_{\mathrm{H1}}\) and limits over-segmentation in the \(\mathcal{D}_{\mathrm{H2}}\) example, while small annotated regions remain difficult to recover. All three self-trained models and their Ensemble achieve higher mean Dice on the \(\mathcal{D}_{\mathrm{H1}}\) test set than on the \(\mathcal{D}_{\mathrm{H2}}\) test set (see Table~\ref{tab:3}).

We used 3D segmentation Grad-CAM~\citep{selvaraju2017gradcam,vinogradova2020seggradcam} to examine which regions contributed to each model's lesion score (Figure~\ref{fig:5}). At each hospital, we selected the test examination with the largest annotated axial lesion cross-section and displayed the slice containing that cross-section. For each self-trained model, we selected the 5\% of voxels with the highest lesion probabilities in the affected breast within 3~mm on either side of the slice. We computed Grad-CAM at the decoder stage using the mean lesion logit minus the mean background logit over those voxels. In the H1 example, the baseline shows positive attribution beyond the lesion boundary, while M1 and M2 show positive attribution within the expert contour.
In the H2 example, all three self-trained models show positive attribution at the lesion center within the expert contour. However, the baseline shows no positive attribution on that slice.

We used the lesion probability and uncertainty maps together to understand how confident the model was about the location and extent of each lesion (Figure~\ref{fig:6}). In the H1 example, much of the lesion interior had a high predicted lesion probability and low uncertainty. Higher uncertainty was concentrated along parts of the boundary, where the predicted probability dropped. This pattern suggests that the model identified the main lesion with confidence and was less sure about exactly where it ended. Similarly, in the H2 example, the model was confident about a smaller central region. Higher uncertainty appeared around its edges and in a few nearby areas, where the model was less sure whether to include the surrounding tissue. In both examples, the uncertainty map adds context to the predicted contour by showing which parts of the lesion boundary may benefit from tighter annotation.

\section{Discussion}
\label{sec:discussion}
In this section, we discuss the contribution of image preprocessing to lesion segmentation and what the self-training experiments reveal about performance across hospitals.
On MAMA-MIA, image preprocessing improves alignment in most examinations, and the largest recorded gains in segmentation occur in the high-motion group. The smaller gains in the low-motion group show that the improvement extends to examinations with less visible motion. We applied the pipeline to the examinations from H1 and H2 before self-training.

The self-training results show that the choice of data for the experiments influences segmentation performance. M1 achieves the highest overall Dice among the individual models and improves on the baseline performance at both \(\mathcal{D}_{\mathrm{H1}}\) and \(\mathcal{D}_{\mathrm{H2}}\). \(\mathcal{D}_{\mathrm{H1}}\) contributed more examinations for self-training than \(\mathcal{D}_{\mathrm{H2}}\) (143 versus 93), and the pretrained baseline achieved higher Dice on the \(\mathcal{D}_{\mathrm{H1}}\) test set. M1 may therefore have benefited from more training examples and more accurate pseudo-labels, although the baseline results provide only indirect evidence of pseudo-label quality. In the local test sets, \(\mathcal{D}_{\mathrm{H1}}\)'s native in-plane spacing was also closer to the median of the retained MAMA-MIA cohort (0.625 mm at H1, 0.938 mm at \(\mathcal{D}_{\mathrm{H2}}\), and 0.703 mm in MAMA-MIA). This similarity may have helped the pretrained model transfer to \(\mathcal{D}_{\mathrm{H1}}\), but the study design cannot isolate the effects of acquisition differences, training-set size, and pseudo-label quality. The Ensemble closely matched M1 at \(\mathcal{D}_{\mathrm{H1}}\) and improved on all three individual models at \(\mathcal{D}_{\mathrm{H2}}\). The benefit of combining the models was therefore more apparent at \(\mathcal{D}_{\mathrm{H2}}\).

The \(\mathcal{D}_{\mathrm{H1}}\) example in Figure~\ref{fig:5} illustrates why the location of a Grad-CAM peak and the extent of a predicted lesion need separate interpretation. M3 had the highest whole-examination Dice in this case (0.767), yet its strongest positive attribution on the displayed slice lay outside the expert contour. M1 and M2 emphasized different portions of the annotated lesion. The Dice score summarizes agreement over the full volume, while Grad-CAM shows which regions contributed to a model's lesion score for the selected voxels.

In Figure~\ref{fig:6}, a band of high entropy follows parts of the predicted lesion margin at H1, where small changes in lesion probability could move the contour. At H2, much of the annotated tissue outside the predicted contour has both low lesion probability and low entropy. Taken together, the two examples explain how entropy can be higher on average in regions of disagreement while leaving some under-segmented tissue unmarked. The entropy map can help a reader identify an ambiguous margin, but a low value alone cannot establish that the lesion has been fully delineated, especially in case of noisy labels.

Figure~\ref{fig:7}A examines the pseudo-label cutoff used for self-training, with the prediction cutoff fixed at \(0.70\) on the test set. Figure~\ref{fig:7}B varies the prediction cutoff at inference, including the \(0.50\) used in Table~\ref{tab:3}. In Figure~\ref{fig:7}A, M1 and M3 vary more across cutoffs at \(\mathcal{D}_{\mathrm{H2}}\) than at \(\mathcal{D}_{\mathrm{H1}}\), and the cutoff associated with the highest Dice differs between models. This suggests that a single confidence cutoff can have different consequences for unsupervised adaptation. The models reported in Table~\ref{tab:3} used a single pseudo-label cutoff of \(0.70\). This suggests that different self-training configurations may benefit from different confidence thresholds.
At inference in Figure~\ref{fig:7}B, changing the cutoff from \(0.50\) to \(0.40\) changes the Ensemble's overall Dice by less than 0.1 percentage points, while higher cutoffs reduce Dice more clearly at \(\mathcal{D}_{\mathrm{H1}}\). The overall score is therefore stable near \(0.50\), although the hospital-specific curves show where stricter filtering affects segmentation. Lowering the inference cutoff can improve lesion coverage by retaining more lesion voxels, but may also increase false positives. Conversely, a higher cutoff can reduce false positives at the expense of missing lesion voxels.

In Figure~\ref{fig:8}A, most examinations from each hospital lie above the equal-Dice line, showing that the higher overall mean reflects gains at both sites. Figure~\ref{fig:8}B illustrates the trade-off between voxel precision and recall across models. M2 recovered the largest share of annotated lesion voxels and had the lowest voxel precision. At the same prediction cutoff, the Ensemble maintained higher mean precision and recall relative to the baseline. The Ensemble's higher Dice thus reflects better coverage of annotated lesions and a smaller proportion of predicted lesion voxels outside the reference masks.

Figure~\ref{fig:9} shows how the models group the same 20 examinations based on their learned features. In the baseline projection, several \(\mathcal{D}_{\mathrm{H1}}\) examinations group together in the upper left, with most \(\mathcal{D}_{\mathrm{H2}}\) examinations lying toward the center and right. In the M3 projection, several examinations from the two hospitals lie close together in the lower right, suggesting that M3 represented some examinations similarly across the hospitals. A group of \(\mathcal{D}_{\mathrm{H1}}\) examinations is still visible in the upper left. All three self-trained models achieved higher overall Dice scores than the baseline, with M1 performing best among the individual models and the ensemble achieving the highest overall Dice.

The scope of the local test evaluation is defined by the two hospital sites and their test sets of ten examinations each. A larger test set covering more hospitals would provide a broader assessment across scanner types, acquisition protocols, and patient populations. In addition, self-training relies on pseudo-labels generated by the pretrained model. Confidence filtering selects voxels with high predicted lesion probabilities, while the quality of the resulting supervision depends on the accuracy of those predictions.

\section{Conclusion and future work}
\label{sec:conclusion}

This paper presents a confidence-filtered self-training approach for breast DCE-MRI lesion segmentation across hospitals and examines the role of preprocessing and hospital-specific and pooled training in model adaptation. The preprocessing pipeline addresses spatial and intensity variation across the DCE-MRI volumes and prepares the images for segmentation. Self-training then adapts the pretrained nnU-Net using unlabeled examinations from the local hospitals. We also combine the predictions of the three local models through mean-logit fusion to form a strong ensemble model. We developed and tested the preprocessing pipeline on the MAMA-MIA dataset, where alignment improved in most examinations and the largest segmentation gains occurred in the high-motion group. We applied the pipeline at both local sites. For lesion segmentation, the Ensemble of the self-trained models achieves the highest mean Dice and outperforms the baseline on the unseen examinations. Performance among the individual self-trained models varied between the hospitals. This result highlights the importance of evaluating each hospital separately as well as the combined test set.

In future work, we plan to extend the evaluation to larger training and test sets from additional hospitals, including a wider range of acquisition protocols, lesion sizes, and motion severity. We will investigate different unsupervised domain adaptation strategies that weight pseudo-labels by confidence or update them during self-training, and compare these with the fixed confidence-filtering method.
Future studies could assess lesion-level sensitivity by lesion size and report false positives per examination at new clinical sites. For screening, it would be particularly useful to determine how often the model misses lesions larger than 5~mm.

\appendix
\titleformat{\section}{\large\bfseries\raggedright}{Appendix~\thesection}{.6em}{}
\section{Breast DCE-MRI preprocessing}
\label{app:preprocessing}
\setcounter{algorithm}{0}
\renewcommand{\thealgorithm}{A.\arabic{algorithm}}
\def\theHalgorithm{appendix.\arabic{algorithm}}

Figure~\ref{fig:2} shows the multi-step preprocessing of the four selected DCE-MRI volumes for the DL model. We applied the same core preprocessing steps to MAMA-MIA (\(\mathcal{D}_{\mathrm{Pre}}\)) and the datasets (\(\mathcal{D}_{\mathrm{H1}}\) and \(\mathcal{D}_{\mathrm{H2}}\)) to bring the images onto a consistent spatial grid and prepare them for the model. The MAMA-MIA volumes were available in NIfTI format~\citep{garrucho2025}. For the local datasets, we converted the DICOM series to NIfTI using \texttt{dcm2niix}~\citep{li2016dcm2niix} and split four-dimensional series into individual three-dimensional volumes where needed. For simplicity, we renumbered the four selected volumes from 0 to 3 in acquisition order across all datasets. We denote them by \(V_0,V_1,V_2,V_3\), with \(V_0\) as the pre-contrast volume. This convention gives the model a consistent channel order across acquisition protocols.

\textbf{1. N4 bias field correction:}
Slowly varying intensity inhomogeneity can change the appearance of the same tissue across the breast and affect the intensity patterns used for co-registration and lesion segmentation. We applied N4 to \(V_0\) within an automatically generated foreground mask~\citep{tustison2010}. We used a shrink factor of 2, maximum iteration counts of \((50,40,30,20)\) across four resolution levels, and a convergence tolerance of \(10^{-7}\). Let \(C_0\) denote the corrected pre-contrast volume. We calculated the correction multiplier \(C_0(\mathbf{x})/V_0(\mathbf{x})\) where the absolute intensity of \(V_0\) exceeded the larger of its first percentile and \(10^{-6}\). We set the multiplier to 1 elsewhere and clipped it to \([0.1,10]\). After confirming that the four volumes shared the same native grid, we applied this multiplier to \(V_1,V_2,V_3\) to obtain \(C_1,C_2,C_3\). Estimating the correction from the pre-contrast volume gives the three post-contrast volumes a shared correction without fitting a separate field to each enhancement pattern.

\textbf{2. Breast region of interest:}
We estimated a breast region of interest (ROI) in the preprocessing pipeline for two reasons: to focus co-registration on the region relevant to lesion segmentation and to use the mask in the postprocessing stage~\ref{sec:postprocess}. We estimated the ROI
from the original fourth volume \(V_3\). In Algorithm~\ref{alg:breast-roi}, \(x\) is the left--right position,
\(z\) identifies the axial slice, and \(y\) increases toward the front
of the body. Positions along \(y\) are expressed in millimeters.

\begin{algorithm}[!htbp]
\caption{Breast ROI estimation}
\label{alg:breast-roi}
\small\raggedright
\begin{algorithmic}[1]
\Require The fourth (last) DCE-MRI volume \(V_3\)
\Ensure Binary breast mask on the original image grid

\State Prepare \(V_3\) for analysis in the axial plane. For oblique
acquisitions, resample onto an axial grid using linear interpolation.
\State Clip intensities at the 0.5th and 99.5th percentiles and scale to \([0,1]\).

\For{each axial slice \(z\) with sufficient foreground}
    \State Let \(p_z\) be the 99th percentile of positive scaled intensities.
    \State Smooth with a 0.8~mm Gaussian filter and threshold at \(0.05p_z\).
    \State Keep the largest connected region and fill holes to obtain
    the body outline.
\EndFor

\State Identify the breast-bearing slices and estimate the front of the
chest wall, \(y_{\mathrm{wall}}(z)\). Smooth the estimates across slices.
\State Set the margin \(d(x,z)\) to increase from 10~mm centrally to
40~mm laterally, with up to 35~mm of additional lateral curvature.
\State Set the posterior boundary at
\(y_{\mathrm{cut}}(x,z)=y_{\mathrm{wall}}(z)-d(x,z)\).
\State In the breast-bearing slices, keep body voxels where
\(y\geq y_{\mathrm{cut}}(x,z)\). Behind the chest wall, limit the region
to the torso width plus 15~mm on each side.
\State Refine the mask by filtering connected regions, filling holes,
closing, and dilation. Keep the result within the selected region.
\State Return the mask to the original grid, using nearest-neighbor
interpolation if the volume was resampled.
\end{algorithmic}
\end{algorithm}
\textbf{3. Co-registration:}
We used the bias-corrected fourth volume, \(C_3\), as the fixed reference and registered \(C_0,C_1,C_2\) to it independently. For each moving volume, we used symmetric normalization (SyN) in ANTsPy~\citep{avants2008} to estimate an affine transformation followed by a non-rigid warp. Both
stages evaluated mutual information (MI) within the breast mask obtained in the preceding step. The non-rigid stage used iteration limits of \((30,15,5)\) from coarse to fine resolution.

Let \(\phi_t(\mathbf{x})\) denote the location in the moving volume \(C_t\) that corresponds to position \(\mathbf{x}\) on the fixed grid. We applied the estimated transformation using B-spline interpolation to obtain
\[
    \widetilde{V}_t(\mathbf{x})
    = C_t\!\left(\phi_t(\mathbf{x})\right),
    \qquad t\in\{0,1,2\},
\]
with \(\widetilde{V}_3=C_3\). The four aligned volumes were then passed to the resampling step.

We used normalized mutual information (NMI) to assess alignment before and after processing~\citep{studholme1999}. In each condition, we compared the first three volumes with the fourth, using the same breast mask and voxels valid in both conditions. For each pair \(A,B\), we computed \(\mathrm{NMI}(A,B)=[H(A)+H(B)]/H(A,B)\), where \(H(A)\) and \(H(B)\) are the individual intensity entropies and \(H(A,B)\) is the joint entropy.
We estimated these entropies from a joint histogram with 100 bins per intensity axis and averaged the three NMI scores for each examination.

\textbf{4. Resampling:}
We resampled the four co-registered volumes to a common grid with 1~mm isotropic spacing, retaining the origin and orientation of the fixed reference. For each spatial axis \(j\), the output size was \(N_j=\max\{2,\operatorname{round}(n_j s_j/s'_j)\}\), where \(n_j\) and \(s_j\) are the size in voxels and voxel spacing of the reference grid, and \(s'_j=1~\mathrm{mm}\) is the target spacing. We used cubic B-spline interpolation for the image intensities and nearest-neighbor interpolation for the binary breast mask. With a common voxel spacing, a model patch of a given size covers the same physical extent across examinations.

\textbf{5. 4D stacking:}
We stacked the four resampled volumes in acquisition order to obtain \(\mathbf{X}\in\mathbb{R}^{N_x\times N_y\times N_z\times 4}\), where the
first three dimensions describe the spatial grid and the fourth indexes the four input channels. For visual quality control, this representation allows the reader to step through the acquisitions at a fixed axial slice and track anatomical landmarks such as the breast contour and chest wall. Comparing the same view before and after co-registration helps identify where these landmarks shifted between the original acquisitions and whether any displacement remains after alignment.

\textbf{6. Intensity normalization:}
We used z-score normalization to reduce variation in intensity scale across examinations. For a voxel at position \(\mathbf{x}\) in input channel \(t\), the normalized intensity was
\[
    \widehat{X}(\mathbf{x},t)
    = \frac{X(\mathbf{x},t)-\mu}{\sigma},
    \qquad t\in\{0,1,2,3\},
\]
where \(\mu\) and \(\sigma\) are the mean and standard deviation computed across all four volumes of the examination. We applied the same values to every channel. This puts the volumes on a common scale and preserves contrast dynamism in each examination.

\textbf{7. Optional steps and quality control:} Figure~\ref{fig:2} shows optional steps for subtraction maps to inspect contrast uptake, and Jacobian maps for examining local deformation. Percent-enhancement can help in showing how strongly tissue enhances relative to its own pre-contrast signal. We kept these maps as an optional visual aid and retained the four volumes used for pretraining as model inputs to keep the input representation consistent during self-training. The vessel-detection branch combines a multiscale Frangi vesselness filter~\citep{frangi1998} with a Hessian-based line-shape filter on the early post-minus-pre subtraction image. This can help identify enhancing vessels that could resemble lesions. We kept the vessel branch disabled in this work because replacing intensities within an estimated vessel mask could potentially alter lesion enhancement where the mask overlaps a lesion, especially when manual annotations are not available.

\section*{CRediT authorship contribution statement}
\textbf{Neel Kanwal:} Conceptualization, Data Curation, Methodology, Software, Experiments, Investigation, Writing -- original draft, Writing -- review \& editing, Visualization.

\textbf{Matthan Caan:} Formal Analysis, Investigation, Validation, Writing -- review \& editing, Supervision.

\textbf{Siri Helene Bertelsen Brandal:} Investigation, Validation, Writing -- review \& editing.

\textbf{Oliver Marcel Geier:} Conceptualization, Data Curation, Investigation, Validation, Writing -- review \& editing, Supervision, Funding acquisition, Project administration.

\section*{Declaration of competing interest}
This research work is objective and unbiased. M.W.A. Caan is a shareholder of Nico.lab International Ltd. The other authors have no relevant financial or non-financial interests to disclose.

\section*{Code availability}
The source code is publicly available on
\href{https://github.com/NeelKanwal/confidence-filtered-self-training}{GitHub}.

\section*{Acknowledgments}
This research is financially supported by Helse Sør-Øst under the Project RESONANCE (2025067).

\section*{Declaration of generative AI use}
The authors used ChatGPT (OpenAI) to refine the wording and improve the readability and flow of the manuscript. The authors take full responsibility for its content.

\bibliographystyle{unsrtnat}
\bibliography{sample}
\end{document}